\documentclass[letterpaper]{article} 
\usepackage[preprint]{aaai2027}  
\usepackage[hyphens]{url}  
\usepackage{graphicx} 
\usepackage{natbib}  
\usepackage{caption} 
\usepackage{algorithm}
\usepackage{algorithmic}

\usepackage{pdfpages}

\usepackage{amssymb}   
\usepackage{amsmath}   
\usepackage{amsfonts}
\usepackage{multirow}

\usepackage{newfloat}
\usepackage{listings}
\DeclareCaptionStyle{ruled}{labelfont=normalfont,labelsep=colon,strut=off} 
\floatstyle{ruled}
\newfloat{listing}{tb}{lst}{}
\floatname{listing}{Listing}

\usepackage{booktabs}

\title{GDGC: Improving Multi-Scene Absolute Pose Regression via Gaussian-Guided Dynamic Graph Construction}
\author{
    Yue Wang\textsuperscript{\rm 1},
    Yi Zhang\textsuperscript{\rm 2}\corresponding,
    Chao Huang\textsuperscript{\rm 3}
}
\affiliations{

    \textsuperscript{\rm 1}School of Computer Science and Technology, Chongqing University of Posts and Telecommunications, Chongqing, China
    \\
    \textsuperscript{\rm 2}School of Artificial Intelligence, Chongqing University of Posts and Telecommunications, Chongqing, China
    \\
    \textsuperscript{\rm 3}School of Integrated Circuits, Chongqing University of Posts and Telecommunications, Chongqing, China
    \\
    d240201041@stu.cqupt.edu.cn, \{zhangyi, huangchao\}@cqupt.edu.cn
}

\begin{document}

\maketitle

\begin{abstract}
Effectively modeling spatial information is crucial for accurate absolute camera pose regression. Existing Transformer-based multi-scene absolute pose regression (MS-APR) methods directly flatten 2D CNN activation maps into a 1D token sequence, but do not explicitly exploit the 2D spatial structure preserved in these activation maps, limiting their ability to model pose-relevant spatial relationships. To this end, we propose a Gaussian-Guided Dynamic Graph Construction (GDGC) module that bridges the CNN backbone and the Transformer encoder. Operating on the CNN activation maps, the proposed module predicts adaptive anisotropic Gaussian parameters at each spatial location and then dynamically constructs a global graph based on the predicted Gaussian distributions and visual features, thereby providing the subsequent Transformer with spatially enhanced representations. Extensive experiments on indoor and outdoor benchmarks demonstrate that the proposed GDGC module reduces the average translation and rotation errors of representative Transformer-based MS-APR methods.
\end{abstract}

\begin{links}
    \link{Code}{https://github.com/WY-2022/GDGC}
\end{links}

\section{Introduction}

Camera re-localization estimates the six-degree-of-freedom camera pose from an input image and supports applications such as robot navigation, autonomous driving, and augmented reality. Feature matching-based localization methods \cite{shi2022clustergnn,barroso2024matching,potje2024xfeat} establish geometric correspondences through local feature matching for subsequent pose estimation. Retrieval+Perspective-n-Point systems
\cite{song2024supergf,cheng2025logs} further incorporate reference image retrieval before local feature matching and PnP-based pose estimation. These geometry-based methods achieve high localization accuracy but typically require complex inference pipelines. Relative Pose Regression methods \cite{turkoglu2021visual,dong2025reloc3r} estimate camera motion relative to retrieved reference images, but require a pose-annotated database and sufficient visual overlap. In contrast, Absolute Pose Regression (APR) methods \cite{kendall2015posenet,kendall2017geometric,wang2020atloc,li2024dl,ferens2025hyperpose} predict camera pose directly from a single RGB image, avoiding explicit retrieval and geometric solvers for efficient deployment \cite{xu2024critical}. Scene-coordinate-based methods \cite{brachmann2021dsac,brachmann2023accelerated,chen2024map} predict 3D scene representations that are used either for geometric pose recovery or for learned pose regression. These representations typically remain tied to a specific scene or map.

\begin{figure}[t]
\centering
\includegraphics[width=0.95\columnwidth]{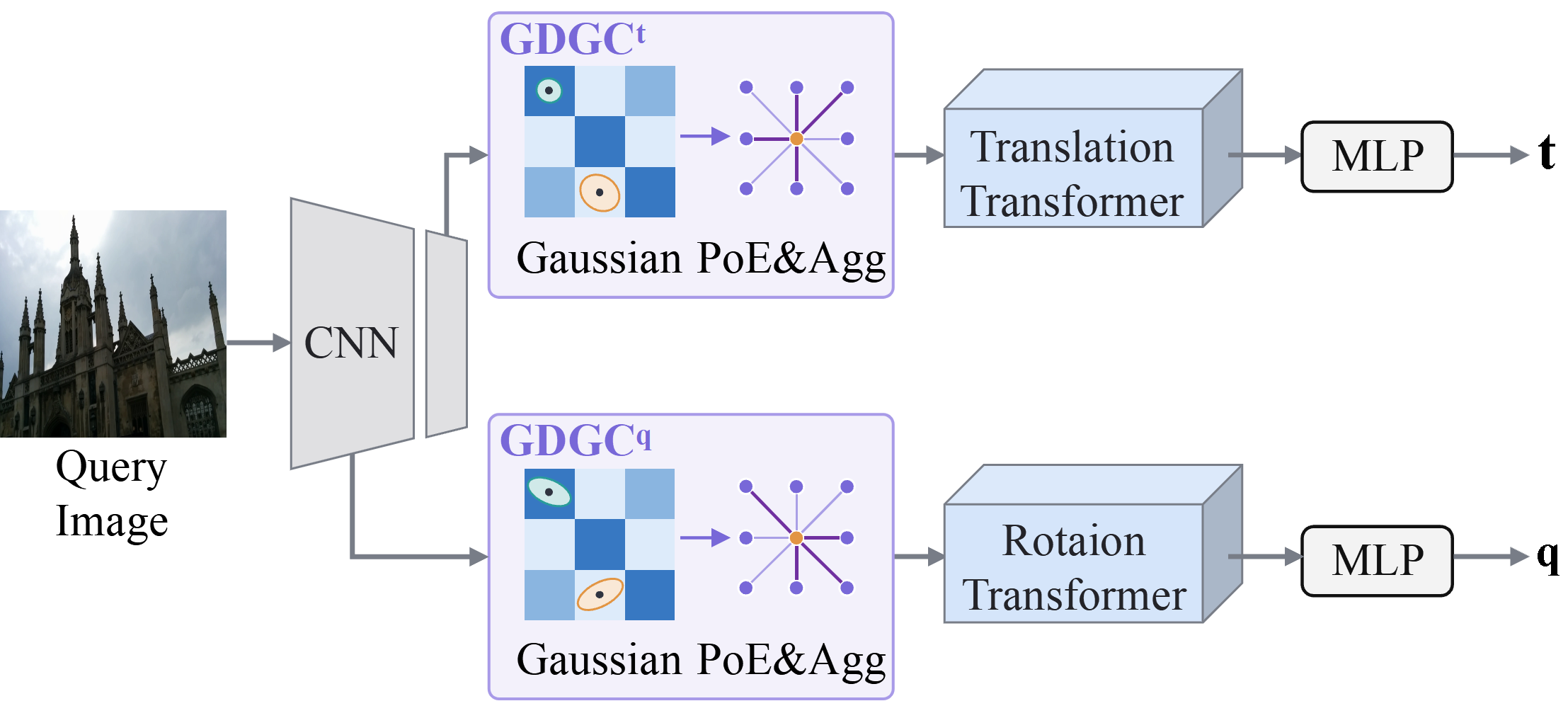}
\caption{
GDGC module plugged into Transformer-based MS-APR. Two branch-specific GDGC modules independently enhance 2D CNN activation maps before projection and tokenization. GDGC is inserted into the original MS-APR pipeline while preserving the remaining baseline components. 
}
\label{fig1}
\end{figure}

Multi-Scene Absolute Pose Regression (MS-APR) extends APR to multiple environments using a single model. MSPN \cite{blanton2020extending} combines a shared CNN feature extractor with scene-specific regressors, establishing an early framework for unified multi-scene localization. More recent Transformer-based methods \cite{shavit2021learning,lee2024activating,ferens2025hyperpose} jointly learn scene-shared features and scene-conditioned pose representations. They use encoders to aggregate visual features and scene-query decoders to generate scene-specific pose representations. Typically, 2D CNN activation maps are projected and flattened into token sequences before being processed by Transformer encoders. Although self-attention enables global token interactions, spatial relationships are modeled mainly after tokenization. Positional encodings provide coordinate cues, but do not explicitly represent the original 2D activation space as an input-adaptive relational structure. Consequently, they may not fully exploit the pose-relevant spatial structure preserved in CNN activation maps.

Recently, vision graph neural networks (ViG) have emerged as a flexible framework that represents image regions as graph nodes and propagates information along explicit edges, enabling the modeling of non-local visual
relationships beyond regular-grid or token-sequence representations
\cite{han2022vision,munir2023mobilevig,munir2024greedyvig,munir2026adaptvig}. Such explicit relational modeling offers a natural way to capture informative spatial dependencies among scene regions. Motivated by this, we investigate how graph-based visual modeling can be adapted to MS-APR by jointly using visual content and spatial structure to construct input-dependent relationships in the original 2D activation space.

We therefore propose the Gaussian-Guided Dynamic Graph Construction (GDGC) module that enhances 2D CNN activation maps through Gaussian-guided, input-dependent graph modeling, as illustrated in Figure \ref{fig1}. Experiments on indoor and outdoor benchmarks show that GDGC reduces the average translation and rotation errors of two representative Transformer-based MS-APR baselines.

Our main contributions are summarized as follows:

\begin{itemize}

\item We propose GDGC, a plug-in module for Transformer-based MS-APR that enhances branch-specific 2D CNN activation maps through explicit input-dependent relational modeling before projection and tokenization.

\item We formulate grid-aligned anisotropic Gaussians and a weighted Product of Experts (PoE) to characterize spatial scale and direction, estimate input-dependent dense edge affinities, and perform soft-weighted relative feature aggregation.

\item We conduct extensive evaluations of GDGC on two representative
Transformer-based MS-APR baselines across indoor and outdoor benchmarks, including synthetic appearance shifts. We further perform component ablations, comparisons with alternative graph designs, capacity controls, and mechanism-oriented analyses.

\end{itemize}

\section{Related Work}

\subsection{Multi-Scene Absolute Pose Regression}

Multi-Scene Absolute Pose Regression (MS-APR) localizes across multiple
environments using a single model. IRPNet \cite{shavit2020we} reduces scene dependence by replacing the scene-specific visual encoder with a generic image-retrieval encoder, although its pose regressors remain scene-specific. MSPN further extends APR to the multi-scene setting by combining
a shared CNN feature extractor with scene-specific regression heads
selected according to the predicted scene \cite{blanton2020extending}. Subsequent studies introduced Transformer architectures into MS-APR. MS-Transformer (MST) \cite{shavit2021learning} adopts Transformer encoders to aggregate pose-relevant CNN features, while scene queries in the Transformer decoders generate scene-conditioned representations, enabling pose regression across multiple scenes within a single model. C2f-MST \cite{shavit2023coarse} extends MST with a coarse-to-fine classification-regression architecture, using precomputed scene-specific position and orientation clusters for coarse pose estimation, followed by residual regression for refinement. ActMST \cite{lee2024activating} further shows that encoder self-attention in MST is underutilized due to distorted query-key embedding spaces and undertrained learnable positional embeddings. It introduces query-key alignment and fixed 2D sinusoidal positional encoding to promote more effective global feature interactions. MS-HyperPose \cite{ferens2025hyperpose} incorporates a hypernetwork \cite{ha2017hypernetworks} into MST to dynamically generate the weights of the translation and rotation regression heads, improving robustness to appearance shifts.

Despite these advances, existing Transformer-based MS-APR methods mainly preserve spatial information through positional encodings and model inter-region relationships via token-level self-attention. Although positional encodings provide coordinate priors \cite{ma2024save}, the MS-APR methods discussed above do not explicitly parameterize input-dependent spatial relationships or region-wise spatial properties such as spatial scale and direction.

\subsection{Graph Construction in Vision Graph Neural Networks}

ViG \cite{han2022vision} represents image regions as graph nodes and learns inter-region interactions through message passing, demonstrating the effectiveness of graph structures in capturing non-local visual
relationships. Later studies have further explored the efficiency and adaptivity of visual graph construction. MobileViG \cite{munir2023mobilevig} reduces computational costs through sparse graph attention. GreedyViG \cite{munir2024greedyvig} introduces input-dependent dynamic graph construction, allowing graph relations to adapt to visual features, while AdaptViG \cite{munir2026adaptvig} further
modulates message passing through adaptive edge weights.

Inspired by this line of work, we explore graph-based relational modeling for MS-APR. GDGC associates each spatial location with a grid-aligned anisotropic Gaussian and combines visual and Gaussian relations to construct an input-dependent weighted graph, thereby providing the subsequent Transformer with spatially enhanced representations.

\section{Methodology}

\subsection{Overall Framework}
\label{sec:overall_framework}

As shown in Figure \ref{fig1}, we insert two structurally identical but
independently parameterized GDGC modules before the original projection
and tokenization stages of the translation and rotation branches. Let $b\in\{t,q\}$ index the two branches and let $\mathbf F^b$ denote the corresponding CNN activation map. The enhanced representation is written as
$\widehat{\mathbf F}^{\,b}
=\mathcal B_{\mathrm{GDGC}}^{b}(\mathbf F^b)$, 
where
$\mathcal B_{\mathrm{GDGC}}^{b}$ denotes the complete GDGC module in
branch $b$.

\begin{figure*}[t]
    \centering
    \includegraphics[width=0.93\textwidth]{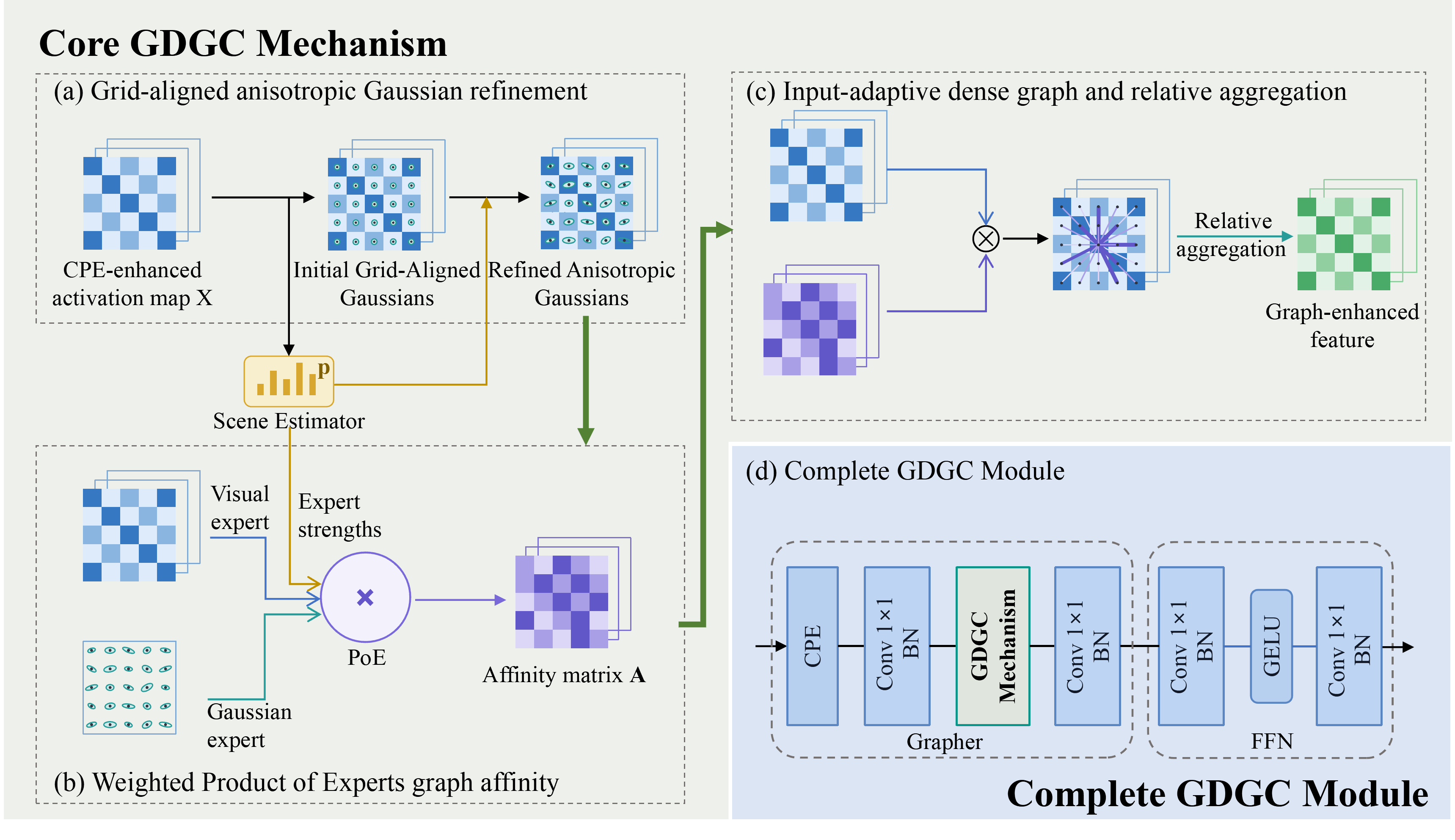}
    \caption{
        Overview of GDGC.
        (a) Scene-conditioned refinement of grid-aligned anisotropic
        Gaussians.
        (b) Weighted PoE fusion of visual and Gaussian relation
        experts.
        (c) Dense affinity-based relative aggregation.
        (d) Complete GDGC module following the
        Grapher-FFN architecture.
        Residual connections and training-only objectives are omitted
        for clarity.
    }
    \label{fig2}
\end{figure*}

Figure \ref{fig2} summarizes the core mechanism and its module-level
architecture. GDGC performs grid-aligned anisotropic Gaussian refinement, weighted Product of Experts (PoE) \cite{hinton2002training} affinity estimation, and soft-weighted relative aggregation.

\subsection{Grid-Aligned Anisotropic Gaussian Modeling}
\label{sec:gaussian_modeling}

As shown in Figure \ref{fig2}(a), GDGC associates each spatial location with an anisotropic Gaussian. The same formulation is independently applied to both pose branches, with the branch superscript omitted below.

Let $\mathbf X\in\mathbb R^{C\times H\times W}$ denote a Conditional Positional Encoding (CPE)-enhanced activation map \cite{chu2021conditional}, and let $N=HW$. Each location $i\in\{1,\ldots,N\}$ is associated with $\mathcal G_i=\mathcal N(\boldsymbol\mu_i,\boldsymbol\Sigma_i)$,
where
\begin{equation}
    \boldsymbol\Sigma_i
    =
    \begin{bmatrix}
        \sigma_{x,i}^{2}
        &
        \rho_i\sigma_{x,i}\sigma_{y,i}
        \\
        \rho_i\sigma_{x,i}\sigma_{y,i}
        &
        \sigma_{y,i}^{2}
    \end{bmatrix}.
\end{equation}
Here, $\sigma_{x,i}$ and $\sigma_{y,i}$ denote spatial scales, $\rho_i$ denotes their cross-axis correlation, and $\boldsymbol\mu_i$ is fixed at the normalized center of the corresponding grid cell.

The Gaussian parameter vector
$\boldsymbol\theta_i=[\sigma_{x,i},\sigma_{y,i},\rho_i]^\top$
is initialized with $[1/W,1/H,0]^\top$. Following the conditional refinement and bounded-update strategy of GPSToken \cite{zhang2026gpstoken}, GDGC predicts a location-dependent residual
$\Delta\boldsymbol\theta_i^{\mathrm{vis}}\in\mathbb R^3$.
Unlike GPSToken, which also refines Gaussian centers and predicts independent texture features, GDGC fixes the centers and predicts residuals only for the Gaussian covariance parameters.

\paragraph{Scene-Conditioned Gaussian Calibration.}
A two-layer GELU MLP $g_{\mathrm{scene}}$ predicts the soft
scene distribution from the Global Average Pooling (GAP) feature:
$\mathbf p=
\operatorname{softmax}
(g_{\mathrm{scene}}(\operatorname{GAP}(\mathbf X)))
\in\mathbb R^S$,
where $S$ is the number of scenes. Given a learnable
scene-offset matrix
$\mathbf E_{\mathrm{scn}}\in\mathbb R^{S\times3}$,
the calibrated residual is
\begin{equation}
    \Delta\boldsymbol\theta_i
    =
    \Delta\boldsymbol\theta_i^{\mathrm{vis}}
    +\mathbf p^\top\mathbf E_{\mathrm{scn}}.
\end{equation}
The visual residual varies across spatial locations, whereas the scene offset is shared within each image.

The final Gaussian parameters are obtained by mapping the calibrated residuals to valid parameter ranges:
\begin{align}
    \sigma_{x,i}
    &=
    \operatorname{sigmoid}
    \left(
        \operatorname{logit}(1/W)
        +\Delta\theta_{i,x}
    \right),\\
    \sigma_{y,i}
    &=
    \operatorname{sigmoid}
    \left(
        \operatorname{logit}(1/H)
        +\Delta\theta_{i,y}
    \right),\\
    \rho_i
    &=
    2\operatorname{sigmoid}
    \left(\Delta\theta_{i,\rho}\right)-1.
\end{align}

The same scene distribution is also used to calibrate the PoE expert strengths.

\subsection{Dynamic Graph Construction via a Weighted Product of Experts}
\label{sec:poe_graph}

As illustrated in Figure \ref{fig2}(b), visual and Gaussian relations
form two complementary experts. Let $\mathbf x_i\in\mathbb R^C$
denote the visual feature at location $i$. For every pair $i\neq j$,
the visual expert uses the squared Euclidean distance
$d_{ij}^{f}=\|\mathbf x_i-\mathbf x_j\|_2^2$ \cite{munir2024greedyvig}.

The Gaussian expert uses the Bhattacharyya distance \cite{choi2003feature}

\begin{equation}
    d_{ij}^{g}
    =
    \frac{1}{8}
    \boldsymbol\delta_{ij}^{\top}
    \overline{\boldsymbol\Sigma}_{ij}^{-1}
    \boldsymbol\delta_{ij}
    +
    \frac{1}{2}
    \log
    \frac{
        \det\overline{\boldsymbol\Sigma}_{ij}
    }{
        \sqrt{
            \det\boldsymbol\Sigma_i
            \det\boldsymbol\Sigma_j
        }
    },
\end{equation}
where
$\boldsymbol\delta_{ij}=\boldsymbol\mu_i-\boldsymbol\mu_j$ and
$\overline{\boldsymbol\Sigma}_{ij}
=(\boldsymbol\Sigma_i+\boldsymbol\Sigma_j)/2$.
The two terms respectively measure center displacement relative to the average covariance and covariance-structure discrepancy.

To make the two experts numerically comparable, each distance is normalized by its source-wise mean:
\begin{equation}
    \widetilde d_{ij}^{\,r}
    =
    \frac{
        d_{ij}^{r}
    }{
        \displaystyle
        \frac{1}{N-1}
        \sum_{k\neq i}d_{ik}^{r}
        +
        \epsilon
    },
    \quad
    r\in\{f,g\},
\end{equation}
In the implementation, the normalizing mean is detached from the gradient.

\paragraph{Scene-Conditioned Expert Calibration.}
The scene distribution modulates the positive strengths of the visual and Gaussian experts:
\begin{equation}
    \begin{bmatrix}
        \lambda_f & \lambda_g
    \end{bmatrix}
    =
    \operatorname{softplus}
    \left(
        \boldsymbol\lambda_0
        +
        \mathbf p^\top\mathbf E_{\lambda}
    \right)
    +
    \epsilon,
\end{equation}
where
$\boldsymbol\lambda_0\in\mathbb R^{1\times2}$ contains shared
learnable base strengths and
$\mathbf E_{\lambda}\in\mathbb R^{S\times2}$ is a learnable scene-offset matrix. The softplus \cite{dugas2000incorporating} is applied element-wise.

The resulting weighted PoE affinity is
\begin{equation}
    a_{ij}
    =
    \operatorname{softmax}_{j\neq i}
    \left(
        -\lambda_f\widetilde d_{ij}^{\,f}
        -
        \lambda_g\widetilde d_{ij}^{\,g}
    \right),
    \quad
    a_{ii}=0.
\end{equation}


Stacking all affinities yields a row-normalized dense matrix $\mathbf A=[a_{ij}]\in\mathbb R^{N\times N}$. Accordingly, GDGC is dynamic through its input-dependent edge weights rather than through thresholding \cite{munir2024greedyvig} or top-$k$ topology selection \cite{han2022vision}.

\subsection{Soft-Weighted Relative Aggregation and the GDGC Module}
\label{sec:gdgc_module}

As shown in Figure \ref{fig2}(c), each location aggregates features from all non-self locations using the affinity matrix:
\begin{equation}
    \mathbf r_i
    =
    \sum_{j\neq i}
    a_{ij}\mathbf x_j
    -
    \mathbf x_i,
    \quad
    \mathbf z_i
    =
    \phi_{\mathrm{rel}}
    \left(
        [\mathbf x_i;\mathbf r_i]
    \right).
\end{equation}
Here, $\mathbf r_i$ is the affinity-weighted residual and $[\cdot\,;\cdot]$ denotes channel-wise concatenation. The fusion operator $\phi_{\mathrm{rel}}$ consists of a $1\times1$ convolution, batch normalization, and GELU, mapping $2C$ channels to $C$ channels. The resulting features $\mathbf z_i$ are reshaped to the original 2D layout. A subsequent $1\times1$ convolution and batch normalization produce the Grapher output, defining the core mapping $\mathcal M_{\mathrm{GDGC}}(\mathbf X)$.

As shown in Figure \ref{fig2}(d), the complete module
$\mathcal B_{\mathrm{GDGC}}$ embeds
$\mathcal M_{\mathrm{GDGC}}$ within the Grapher-FFN architecture adopted in GreedyViG and AdaptViG \cite{munir2024greedyvig,munir2026adaptvig}, with residual connections applied to both the Grapher and the FFN.

\subsection{Training Objectives}
\label{sec:training_objectives}

Let $\mathcal L_{\mathrm{base}}$ denote the complete original objective of the baseline MS-APR model. We add Gaussian residual regularization and auxiliary scene supervision.

\paragraph{Gaussian Residual Regularization.}
Let $m$ index images in the current mini-batch, $i$ spatial locations,
$b\in\{t,q\}$ the two pose branches, and
$k\in\{x,y,\rho\}$ the residual components. The final unconstrained
residual component after scene calibration is denoted by
$\Delta\theta_{m,i,k}^{b}$. We define
\begin{equation}
\begin{aligned}
    \mathcal L_{\mathrm{GR}}
    &=
    \frac{1}{2}
    \sum_{b\in\{t,q\}}
    \sum_{k\in\{x,y,\rho\}}
    \omega_k
    \\
    &\quad\times
    \left(
    \begin{aligned}
        &
        \mathbb E_{m,i}
        \left[
            \left(
                \Delta\theta_{m,i,k}^{b}
            \right)^2
        \right]
        \\
        &-
        \alpha
        \log
        \left(
            \mathbb E_m
            \left[
                \operatorname{Std}_i
                \left(
                    \Delta\theta_{m,i,k}^{b}
                \right)
            \right]
            +
            \epsilon
        \right)
    \end{aligned}
    \right).
\end{aligned}
\end{equation}
Here, $\mathbb E_{m,i}$ averages over mini-batch images and spatial locations, while $\operatorname{Std}_i$ is computed over the spatial
locations of each image before $\mathbb E_m$ averages over the mini-batch. We use $\omega_x=\omega_y=1$ and $\omega_\rho=1/2$. The first term limits the residual magnitude, whereas the second discourages spatially uniform refinements; $\alpha$ controls their balance.

\paragraph{Auxiliary Scene Supervision.}
Let $p_y^b$ denote the probability assigned by branch
$b\in\{t,q\}$ to the ground-truth scene label $y$. The auxiliary loss is
$\mathcal L_{\mathrm{SAux}}
=-\frac{1}{2}\sum_{b\in\{t,q\}}\log p_y^b$.

\paragraph{Overall Objective.}
The total objective is
$\mathcal L
=\mathcal L_{\mathrm{base}}
+\lambda_{\mathrm{GR}}\mathcal L_{\mathrm{GR}}
+\lambda_{\mathrm{SAux}}\mathcal L_{\mathrm{SAux}}$,
where $\lambda_{\mathrm{GR}}$ and
$\lambda_{\mathrm{SAux}}$ weight the two auxiliary objectives.

\section{Experiments}
\label{sec:experiments}

We use two representative Transformer-based MS-APR baselines, MST and ActMST, and compare each baseline with its GDGC and Hypernet variants
\cite{ferens2025hyperpose}. We further conduct component ablations, comparisons with alternative graph designs, capacity controls, and mechanism-oriented analyses.

\subsection{Experimental Setup}
\label{sec:experimental_setup}
\begin{table*}[t]
    \centering
    \small
    \begin{tabular}{lccccc}
        \toprule
        Method
        & King's College
        & Old Hospital
        & Shop Facade
        & St. Mary
        & Avg. \\
        \midrule

        MSPN$^{\dagger}$
        & 1.73/3.65
        & 2.55/4.05
        & 2.92/7.49
        & 2.67/6.18
        & 2.47/5.34 \\

        c2f-MST
        & 1.02/2.46
        & 1.99/2.89
        & 0.81/3.53
        & 1.30/3.84
        & 1.28/3.18 \\
        
        \midrule
        
        MST
        & 0.87/\textbf{1.27}
        & 1.76/2.38
        & 0.77/3.39
        & 1.54/3.88
        & 1.24/2.73 \\

        \quad + Hypernet
        & \textbf{0.76}/1.30
        & 2.41/2.55
        & 0.80/3.64
        & 1.61/\textbf{3.28}
        & 1.40/2.69 \\

        \quad + GDGC (ours)
        & \textbf{0.76}/1.44
        & \textbf{1.46}/\textbf{2.32}
        & \textbf{0.75}/\textbf{2.92}
        & \textbf{1.34}/3.52
        & \textbf{1.08}/\textbf{2.55} \\

        \midrule

        ActMST
        & 0.82/1.40
        & 1.63/\textbf{2.08}
        & 0.73/2.55
        & 1.73/3.55
        & 1.23/2.40 \\

        \quad + Hypernet
        & 0.85/1.15
        & 1.91/2.22
        & \textbf{0.67}/2.97
        & 1.64/\textbf{3.08}
        & 1.27/2.36 \\

        \quad + GDGC (ours)
        & \textbf{0.68}/\textbf{1.11}
        & \textbf{1.58}/2.23
        & 0.70/\textbf{2.38}
        & \textbf{1.34}/3.17
        & \textbf{1.08}/\textbf{2.22} \\

        \bottomrule
    \end{tabular}
\caption{
Results on Cambridge Landmarks. Entries report average scene-wise median translation/rotation errors (m/$^\circ$). Avg. denotes the arithmetic mean of the scene-wise median errors. Results marked with $^{\dagger}$ are taken from the original MSPN paper \cite{blanton2020extending} and were not reproduced in our unified environment.
}
\label{tab:main_cambridge}
\end{table*}

\begin{table*}[t]
    \centering
        \small
    \begin{tabular}{lcccccccc}
        \toprule
        Method
        & Chess
        & Fire
        & Heads
        & Office
        & Pumpkin
        & Red Kitchen
        & Stairs
        & Avg. \\
        \midrule

        MSPN$^{\dagger}$
        & 0.09/4.76
        & 0.29/10.5
        & 0.16/13.1
        & 0.16/6.80
        & 0.19/5.50
        & 0.21/6.61
        & 0.31/11.6
        & 0.20/8.41 \\

        c2f-MST
        & 0.10/5.10
        & 0.22/10.4
        & 0.13/11.2
        & 0.17/6.19
        & 0.19/5.27
        & 0.17/6.81
        & 0.25/7.83
        & 0.18/7.54 \\
        
        \midrule
        
        MST
        & \textbf{0.10}/\textbf{4.63}
        & 0.22/\textbf{9.25}
        & 0.14/12.1
        & 0.17/\textbf{5.70}
        & 0.17/4.90
        & \textbf{0.17}/6.34
        & 0.28/8.38
        & 0.18/7.33 \\

        \quad + Hypernet
        & \textbf{0.10}/5.13
        & 0.24/10.7
        & \textbf{0.12}/\textbf{10.4}
        & 0.18/6.73
        & 0.19/5.12
        & 0.19/7.11
        & 0.28/7.80
        & 0.19/7.57 \\

        \quad + GDGC (ours)
        & \textbf{0.10}/5.03
        & \textbf{0.21}/9.43
        & \textbf{0.12}/10.9
        & \textbf{0.16}/5.98
        & \textbf{0.16}/\textbf{4.24}
        & \textbf{0.17}/\textbf{6.28}
        & \textbf{0.26}/\textbf{7.18}
        & \textbf{0.17}/\textbf{7.01} \\

        \midrule

        ActMST
        & \textbf{0.10}/\textbf{3.99}
        & 0.25/9.97
        & \textbf{0.13}/11.1
        & 0.17/\textbf{5.11}
        & \textbf{0.17}/\textbf{3.54}
        & 0.17/\textbf{5.32}
        & 0.30/7.87
        & 0.18/6.70 \\

        \quad + Hypernet
        & \textbf{0.10}/4.99
        & 0.24/10.5
        & 0.16/11.3
        & 0.17/6.00
        & 0.18/4.90
        & 0.20/6.95
        & \textbf{0.26}/7.28
        & 0.19/7.42 \\

        \quad + GDGC (ours)
        & \textbf{0.10}/4.05
        & \textbf{0.22}/\textbf{9.09}
        & \textbf{0.13}/\textbf{10.7}
        & \textbf{0.16}/5.21
        & \textbf{0.17}/3.64
        & \textbf{0.16}/5.62
        & 0.28/\textbf{6.49}
        & \textbf{0.17}/\textbf{6.40} \\

        \bottomrule
    \end{tabular}
\caption{
Results on 7 Scenes. Entries report average scene-wise median translation/rotation errors (m/$^\circ$). Avg. denotes the arithmetic mean of the scene-wise median errors. Results marked with $^{\dagger}$ are taken from the original MSPN paper \cite{blanton2020extending} and were not reproduced in our unified environment.
}
\label{tab:main_7scenes}
\end{table*}

\begin{table*}[t]
    \centering
    \small
    \begin{tabular}{lcccccccc}
        \toprule
        \multirow{2}{*}{Method}
        & \multicolumn{4}{c}{Cambridge Landmarks}
        & \multicolumn{4}{c}{7 Scenes} \\
        \cmidrule(lr){2-5}
        \cmidrule(lr){6-9}
        & $(1\mathrm{m},5^\circ)$
        & $(1\mathrm{m},10^\circ)$
        & $(2\mathrm{m},5^\circ)$
        & $(2\mathrm{m},10^\circ)$
        & $(0.2\mathrm{m},5^\circ)$
        & $(0.2\mathrm{m},10^\circ)$
        & $(0.3\mathrm{m},5^\circ)$
        & $(0.3\mathrm{m},10^\circ)$ \\
        \midrule

        MST
        & 37.5
        & 44.6
        & 63.5
        & 74.1
        & 24.6
        & 45.7
        & 28.9
        & 57.3 \\

        \quad + Hypernet
        & 41.9
        & 46.3
        & 61.5
        & 70.2
        & 22.0
        & 45.6
        & 26.3
        & 56.7 \\

        \quad + GDGC (ours)
        & \textbf{42.6}
        & \textbf{48.2}
        & \textbf{65.3}
        & \textbf{75.9}
        & \textbf{25.7}
        & \textbf{47.0}
        & \textbf{30.1}
        & \textbf{60.5} \\

        \midrule

        ActMST
        & 40.5
        & 42.8
        & 67.0
        & 72.9
        & \textbf{29.9}
        & 46.9
        & \textbf{36.3}
        & 59.2 \\

        \quad + Hypernet
        & 42.5
        & 46.7
        & 64.4
        & 72.1
        & 23.7
        & 45.4
        & 27.9
        & 56.9 \\

        \quad + GDGC (ours)
        & \textbf{50.0}
        & \textbf{53.1}
        & \textbf{72.1}
        & \textbf{78.0}
        & 29.5
        & \textbf{49.4}
        & 34.3
        & \textbf{60.3} \\
        \bottomrule
    \end{tabular}
\caption{
Average localization recall (\%) on Cambridge Landmarks and 7 Scenes under different translation and rotation thresholds.
}
\label{tab:recall_cambridge_7scenes}
\end{table*}

\paragraph{Datasets.}
We evaluate multi-scene absolute pose regression on 7 Scenes \cite{shotton2013scene} and Cambridge Landmarks \cite{kendall2015posenet}. 7 Scenes contains seven indoor environments. Cambridge Landmarks comprises large-scale outdoor urban landmark scenes, and following the common MS-APR protocol for Cambridge Landmarks, we use four scenes.

We further evaluate robustness to appearance changes on Extended
Cambridge Landmarks (ECL), introduced by HyperPose \cite{ferens2025hyperpose}. ECL is constructed from Cambridge Landmarks using a generative image-editing model \cite{brooks2023instructpix2pix} to synthesize three appearance-shift variants. All models are trained only on the original Cambridge Landmarks training set and evaluated on these variants without adaptation.

\paragraph{Metrics.}
We report median translation and rotation errors in meters and degrees. We also report localization recall, defined as the percentage of test images whose translation and rotation errors jointly satisfy a threshold.
Cambridge uses translation thresholds $\{1,2\}\,\mathrm{m}$ and rotation thresholds $\{5,10\}^{\circ}$; 7 Scenes uses $\{0.2,0.3\}\,\mathrm{m}$ with the same rotation thresholds \cite{lee2024activating}. Recall is
macro-averaged across scenes.

\paragraph{Implementation Details.}
All reproduced and comparative experiments conducted by us use the
same hardware and software environment. The results of MSPN are taken from the original paper \cite{blanton2020extending}, as no official
implementation is available. C2f-MST was trained from scratch following its original training protocol. For competing methods reproduced by us, we strictly follow the training strategies, hyperparameter settings, and evaluation protocols reported in their original papers. The ActMST+Hypernet variant follows the MS-HyperPose implementation and training protocol.

All GDGC variants are trained on a single NVIDIA RTX 4090 GPU using Adam
with $\beta_1=0.9$, $\beta_2=0.999$, and $\epsilon=10^{-10}$, with a batch size of 8. For 7 Scenes, we train for 30 epochs with an initial
learning rate of $1\times10^{-4}$; the learning rate is multiplied by
$0.5$ every 10 epochs. For Cambridge Landmarks, we train for 550 epochs
with the same initial learning rate, which is multiplied by $0.75$ every 200 epochs, after which we freeze the CNN backbone and the rotation branch and fine-tune the translation branch for 50 epochs. During fine-tuning, the learning rate is initialized to $1\times10^{-4}$ and multiplied by $0.75$ every 20 epochs.

Additional implementation details are provided in the supplementary material.

\subsection{Results on Standard Benchmarks}
\label{sec:main_results}

Tables~\ref{tab:main_cambridge} and~\ref{tab:main_7scenes} report the localization errors on Cambridge Landmarks and 7 Scenes. MSPN and C2f-MST are included as additional MS-APR references. Across both datasets, GDGC achieves the lowest average translation and rotation errors within both baseline groups, outperforming the corresponding host baselines and Hypernet variants. At the scene level, relative to the host baselines, GDGC reduces translation error in all 8 baseline--scene comparisons on Cambridge Landmarks and in 9 of the 14 comparisons on 7 Scenes. 


Table~\ref{tab:recall_cambridge_7scenes} shows a similar overall trend. GDGC improves 14 of the 16 baseline--threshold comparisons. The only exceptions are the two stricter $5^\circ$ thresholds for ActMST on
7 Scenes, where the baseline performs slightly better. 

\begin{table}[t]
    \centering
    \small
    \setlength{\tabcolsep}{2pt}
    \begin{tabular}{lcccc}
        \toprule
        Method
        & Winter
        & Summer
        & Evening
        & Avg. \\
        \midrule

        MST
        & 1.42/3.25
        & 1.33/3.03
        & 1.65/5.70
        & 1.47/3.99 \\

        \quad + Hypernet
        & 1.52/3.24
        & 1.46/\textbf{2.78}
        & 1.99/5.37
        & 1.66/\textbf{3.80} \\

        \quad + GDGC (ours)
        & \textbf{1.15}/\textbf{3.19}
        & \textbf{1.18}/2.97
        & \textbf{1.52}/5.57
        & \textbf{1.28}/3.91 \\

        \midrule

        ActMST
        & 1.38/2.97
        & 1.31/2.81
        & 1.71/4.40
        & 1.47/3.39 \\

        \quad + Hypernet
        & 1.33/\textbf{2.84}
        & 1.33/\textbf{2.53}
        & 1.75/4.36
        & 1.47/3.24 \\

        \quad + GDGC (ours)
        & \textbf{1.10}/2.92
        & \textbf{1.17}/2.61
        & \textbf{1.54}/\textbf{4.09}
        & \textbf{1.27}/\textbf{3.21} \\

        \bottomrule
    \end{tabular}
\caption{
Generalization under synthetic appearance shifts on ECL. Entries report average scene-wise median translation/rotation errors (m/$^\circ$). Avg. denotes the average performance over Winter, Summer, and Evening.}
\label{tab:synthetic_shifts}
\end{table}

\begin{table}[t]
    \centering
        \small
    \setlength{\tabcolsep}{2pt}
    \begin{tabular}{lcccc}
        \toprule
        \multirow{2}{*}{Method}
        & \multicolumn{4}{c}{Avg.} \\
        \cmidrule(lr){2-5}
        & $(1\mathrm{m},5^\circ)$
        & $(1\mathrm{m},10^\circ)$
        & $(2\mathrm{m},5^\circ)$
        & $(2\mathrm{m},10^\circ)$ \\
        \midrule

        MST
        & 28.37
        & 34.30
        & 51.13
        & 63.33 \\

        \quad + Hypernet
        & 31.37
        & 35.53
        & 52.93
        & 61.07 \\

        \quad + GDGC (ours)
        & \textbf{31.83}
        & \textbf{39.10}
        & \textbf{53.27}
        & \textbf{66.23} \\

        \midrule

        ActMST
        & 32.37
        & 36.03
        & 55.40
        & 64.00 \\

        \quad + Hypernet
        & 35.20
        & 39.07
        & 55.63
        & 62.93 \\

        \quad + GDGC (ours)
        & \textbf{38.23}
        & \textbf{42.57}
        & \textbf{60.30}
        & \textbf{68.37} \\

        \bottomrule
    \end{tabular}
\caption{
Macro-averaged localization recall (\%) under three synthetic appearance-shift conditions on ECL. For each method, recall is first averaged across scenes within each condition and then averaged over Winter, Summer, and Evening.}
\label{tab:synthetic_recall_avg}
\end{table}

\begin{table}[t]
    \centering
        \small
    \begin{tabular}{lc}
        \toprule
        Method
        & 7 Scenes \\
        \midrule

        ActMST
        & 0.18/6.70 \\

        Visual expert only
        & 0.18/6.99 \\

        Gaussian expert only
        & 0.18/6.90 \\

        GDGC (isotropic)
        & 0.19/6.77 \\

        GDGC
        & \textbf{0.17}/\textbf{6.40} \\

        \bottomrule
    \end{tabular}
\caption{
Ablation of graph construction designs on 7 Scenes. Entries report average
scene-wise median translation/rotation errors (m/$^\circ$).}
\label{tab:module_design}
\end{table}

\begin{table}[t]
    \centering
        \small
    \begin{tabular}{lcc}
        \toprule
        Method
        & Outdoor  & Indoor\\
        \midrule

        ActMST
        & 1.23/2.40 & 0.18/6.70 \\

        GDGC w/o GR \& SC
        & 1.21/2.38 & 0.18/6.82 \\

        GDGC w/o GR
        & 1.16/2.28 & 0.18/6.64 \\

        GDGC w/o SC
        & 1.15/2.26 & 0.18/6.44 \\

        GDGC
        & \textbf{1.08}/\textbf{2.22} & \textbf{0.17}/\textbf{6.40} \\

        \bottomrule
    \end{tabular}
\caption{
Ablation of Gaussian residual regularization (GR) and scene-conditioned calibration (SC) on Cambridge Landmarks (Outdoor) and 7 Scenes (Indoor). SC comprises the scene estimator, Gaussian residual and PoE-strength calibration, and auxiliary scene supervision. Entries report average scene-wise median translation/rotation errors (m/$^\circ$).}
\label{tab:objective_ablation}
\end{table}

\begin{table}[t]
    \centering
        \small
    \begin{tabular}{lc}
        \toprule
        Method & 7 Scenes \\
        \midrule

        GDGC w/o Scene Estimator
        & 0.18/6.75 \\

        GDGC w/o Auxiliary Scene Loss
        & 0.18/6.57 \\

        GDGC w/o Gaussian Residual Calibration
        & 0.17/6.74 \\

        GDGC w/o PoE Strength Calibration
        & 0.18/6.73 \\

        GDGC
        & \textbf{0.17}/\textbf{6.40} \\

        \bottomrule
    \end{tabular}
    \caption{
    Ablation of individual scene-calibration components on 7 Scenes. Entries report average scene-wise median translation/rotation errors (m/$^\circ$). The variant w/o Scene Estimator uses uniform scene probabilities and disables auxiliary scene supervision, while retaining Gaussian residual and PoE strength calibration.}
    \label{tab:scene_calibration_ablation}
\end{table}

\begin{table}[t]
    \centering
        \small
    \begin{tabular}{lc}
        \toprule
        Method
        & 7 Scenes \\
        \midrule

        Fixed-grid squared L2
        & 0.18/6.81 \\

        Visual + Fixed-grid squared L2
        & 0.18/6.73 \\

        Visual + Static Learned Gaussian
        & 0.18/6.61 \\

        GDGC w/o SC
        & 0.18/6.44 \\

        GDGC
        & \textbf{0.17}/\textbf{6.40} \\

        \bottomrule
    \end{tabular}
\caption{
Comparison of spatial-prior designs on 7 Scenes. Entries report average scene-wise median translation/rotation errors (m/$^\circ$).
}
    \label{tab:spatial_prior_ablation}
\end{table}

\begin{table}[t]
    \centering
    \small
    \begin{tabular}{lcc}
        \toprule
        Method
        & 7 Scenes \\
        \midrule

        ActMST
         & 0.18/6.70 \\

        \addlinespace[2pt]
        \multicolumn{2}{l}{\itshape Alternative graph modules} \\

        GreedyViG block 
        & 0.18/6.89 \\

        MobileViG block
         & 0.18/6.64 \\

        AdaptViG (Adaptive Graph Conv)
        & 0.19/6.92 \\

        AdaptViG (Global Attention)
         & 0.18/6.97 \\

        \addlinespace[2pt]
        \multicolumn{2}{l}{\itshape Capacity controls} \\

        Extra MBConv \cite{sandler2018mobilenetv2}
         & 0.18/6.96 \\

        Extra Transformer layer
         & 0.18/6.55 \\

        \midrule

        GDGC
         & \textbf{0.17}/\textbf{6.40} \\

        \bottomrule
    \end{tabular}
\caption{
Comparison with alternative graph modules and capacity controls on 7 Scenes. Entries report average scene-wise median translation/rotation errors (m/$^\circ$).}
\label{tab:alternative_designs}
\end{table}

\subsection{Generalization under Synthetic Appearance Shifts}
\label{sec:synthetic_shifts}

Across the Winter, Summer, and Evening shifts, GDGC consistently outperforms its host baselines in translation error (Table~\ref{tab:synthetic_shifts}). Notably, it also achieves lower translation error than the Hypernet variants specifically designed for appearance-robust pose regression. GDGC further ranks first at all four shifted-domain recall thresholds within both baseline groups (Table~\ref{tab:synthetic_recall_avg}).

\subsection{Ablation Studies}
\label{sec:ablations}

All ablations use ActMST \cite{lee2024activating} as the host baseline.

\paragraph{Relation Design.}
Table~\ref{tab:module_design} shows that neither the visual nor the Gaussian relation expert alone reproduces the full improvement. Combining them through the weighted PoE performs best, whereas replacing the anisotropic Gaussians with isotropic ones degrades both metrics. These results support both expert complementarity and directional Gaussian modeling.

\paragraph{Regularization and Scene Calibration.}
Table~\ref{tab:objective_ablation} shows that Gaussian residual regularization (GR) provides the larger gain, while scene-conditioned calibration (SC) offers complementary improvement. The component-wise ablations in Table~\ref{tab:scene_calibration_ablation} further demonstrate the contributions of the scene estimator, auxiliary supervision, Gaussian residual calibration, and PoE strength calibration, with the full GDGC achieving the best overall performance.

\paragraph{Spatial Prior Design.}
We evaluate (a) fixed-grid squared Euclidean distances, (b) visual distances combined with (a), and (c) visual distances combined with Gaussian distances using static learned covariances shared across images. To isolate input-adaptive Gaussian modeling, we compare (c) with GDGC w/o SC; both retain GR and omit SC. The results in Table~\ref{tab:spatial_prior_ablation} support the benefit of input-adaptive Gaussian modeling over a simpler input-independent spatial prior.

\subsection{Alternative Graph Construction and Capacity Controls}
\label{sec:alternative_designs}

Existing graph modules do not reproduce the improvement of GDGC (Table~\ref{tab:alternative_designs}). ActMST contains $18.53$M parameters, while adding GDGC increases to $19.76$M. The MBConv and Transformer controls contain $19.88$M and $20.64$M parameters, respectively, yet achieve inferior results, indicating that
the improvement is not merely due to increased model capacity. We further evaluated the MobileViG block and the extra Transformer layer on Cambridge Landmarks, as they showed the closest performance to GDGC on 7 Scenes. They achieve 1.26m/2.47$^\circ$ and 1.23m/2.30$^\circ$, respectively, compared with GDGC's 1.08m/2.22$^\circ$.

\subsection{Qualitative and Mechanistic Analysis}
\label{sec:qualitative_analysis}
\begin{figure}[!t]
    \centering
    \includegraphics[width=\columnwidth]{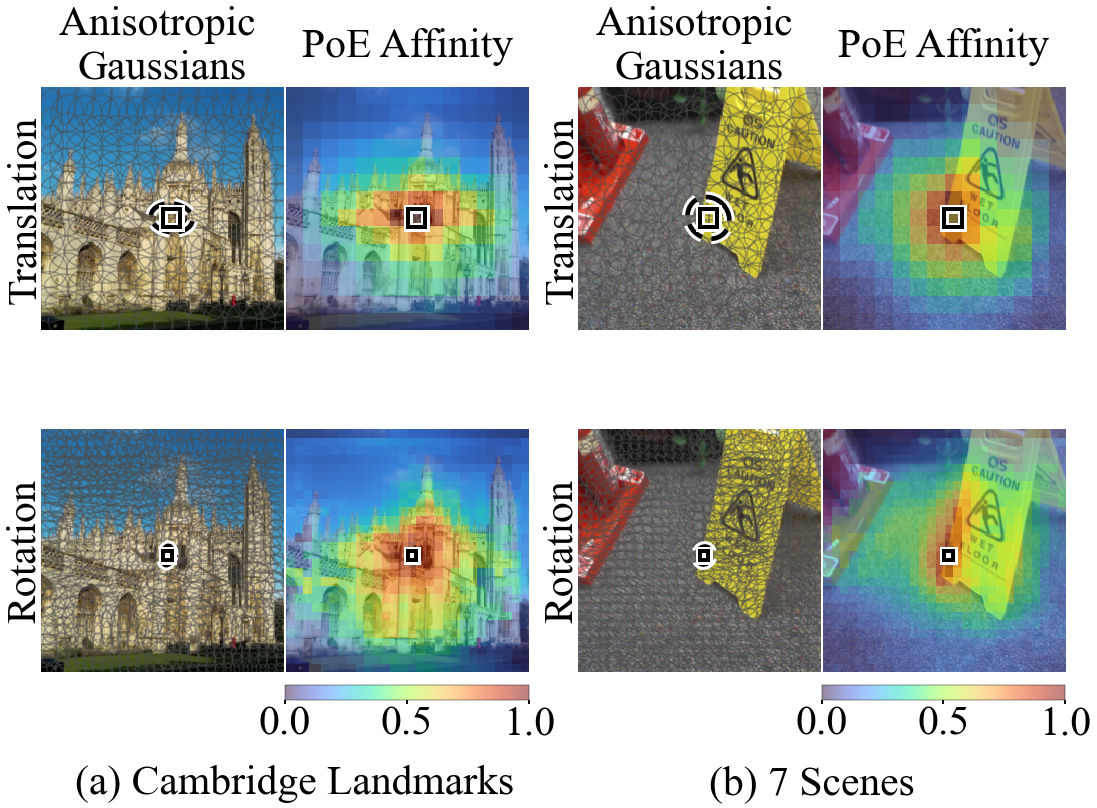}
    \caption{
        Learned anisotropic Gaussians and center-query PoE affinities on
        (a) Cambridge Landmarks and (b) 7 Scenes.
        Ellipses depict the predicted covariance at each grid location,
        and heatmaps show the normalized PoE affinities from the
        marked query. Warmer colors indicate larger affinities.
    }
    \label{fig3}
\end{figure}

Figure \ref{fig3} visualizes the learned Gaussian
covariance patterns and the corresponding PoE affinities for a fixed center-grid query. For the shown inputs, Gaussian shapes and affinity patterns vary across spatial locations and pose branches, demonstrating
branch-dependent spatial relation modeling.

For covariance $\boldsymbol{\Sigma}_i$, we define the anisotropy ratio as
$ratio_i=\sqrt{\lambda_{\max}(\boldsymbol{\Sigma}_i)/
\lambda_{\min}(\boldsymbol{\Sigma}_i)}$,
where $ratio_i=1$ denotes isotropy. For each image and branch, we compute
the median $ratio_i$ and the fraction of nodes with $ratio_i>2$, average these statistics within each scene, and then macro-average across scenes. Dataset-level statistics further quantify this branch-specific behavior. On 7 Scenes, the macro-averaged median ratios are $1.081$ and $1.578$
for the translation and rotation branches, with corresponding $ratio_i>2$ fractions of $0.00\%$ and $22.18\%$. On Cambridge Landmarks, the respective values are $1.292$ and $1.582$, with fractions of $10.03\%$ and $25.87\%$. Across all 11 scenes, the rotation branch exhibits stronger anisotropy than the translation branch, indicating consistent branch-specific use of Gaussian covariance patterns rather than an effect confined to selected examples. 

\subsection{Computational Cost}
GDGC's dense affinity computation has $O(N^2)$ complexity with respect to the number of spatial locations, similar to that of Transformer self-attention. We profile ActMST and ActMST+GDGC with a batch size of 1. At the original feature-map resolution, inference latency increases from $15.27$ to $18.90$ms. Peak allocated GPU memory increases from $130.75$ to $135.73$MiB, while peak incremental forward memory increases from $50.13$ to $50.34$MiB. The parameter count increases from $18.53$ to $19.76$M, and model size increases from $74.5$ to $79.5$MB. Overall, the increases in computational cost and memory usage introduced by GDGC are modest and manageable.

\section{Conclusion}
We proposed GDGC, a plug-in module that enhances Transformer-based MS-APR by modeling input-dependent spatial relations in 2D CNN activation maps through anisotropic Gaussians and weighted PoE affinities. Experiments on indoor, outdoor, and synthetic appearance-shift benchmarks demonstrate that the proposed GDGC module reduces average translation and rotation errors compared with representative baselines.


\bibliography{aaai2027}


\clearpage


\section*{Supplementary material}

# Supplementary Material for GDGC: Improving Multi-Scene Absolute Pose Regression via Gaussian-Guided Dynamic Graph Construction

## Additional Implementation Details

### Gaussian Refinement Implementation and Relation to GPSToken

We provide additional implementation details of the refinement module and clarify its relationship to GPSToken (Zhang et al. 2026).

The Gaussian refinement module uses attention blocks adapted from GPSToken. It retains the residual self-attention and MLP design, while changing the conditioning mechanism and prediction targets for the MS-APR setting. In GPSToken, each Gaussian token is conditioned on regional features extracted using `RoIAlign`. In GDGC, the spatially aligned CNN feature is reintroduced before each refinement block.

GPSToken refines five geometric parameters, $(\sigma_x, \sigma_y, \rho, x, y)$, where $(x, y)$ denotes the Gaussian center, and additionally predicts an independent content feature for Gaussian splatting and image reconstruction. In contrast, GDGC fixes the Gaussian centers at their corresponding grid-cell centers and refines only the covariance-related parameters $(\sigma_x, \sigma_y, \rho)$. The resulting Gaussians define the Gaussian relation expert used for dynamic graph construction, rather than being used for rendering or reconstruction.

In our implementation, the Gaussian refinement module comprises 6 refinement blocks with 8 attention heads and an MLP expansion ratio of 4. Attention dropout is disabled, and the scene-conditioned Gaussian residual offsets are initialized to zero.

### Additional GDGC Module Settings

The complete GDGC module follows the Grapher-FFN architecture adopted in GreedyViG (Munir et al. 2024) and AdaptViG (Munir, Rahman, and Marculescu 2026). Within this architecture, the original graph operator is replaced by the proposed Gaussian-guided weighted-PoE affinity estimation and soft-weighted relative aggregation described in the main paper.

The mathematical definitions of the visual and Gaussian relation experts, source-wise distance normalization, weighted PoE affinity, and relative aggregation are therefore not repeated here. Conditional positional encoding (CPE) (Chu et al. 2021) is implemented using a $7 \times 7$ depth-wise convolution. The auxiliary scene estimator uses GAP–Linear$(C, C)$–GELU–Linear$(C, S)$, where $C$ denotes the branch-specific channel dimension and $S$ the number of scenes. Both the shared base expert-strength parameters and the scene-conditioned expert-strength offsets are initialized to zero. Relative feature fusion uses a shared $1 \times 1$ Conv–BN–GELU block. The FFN expansion ratio is 4, the layer-scale initialization is $10^{-3}$, the DropPath rate is 0, the correlation coefficient is clamped to $[-0.999, 0.999]$, and the GDGC numerical stability constant is $\epsilon = 10^{-6}$.

## Additional Training Details

### Loss Assembly

Let $\mathcal{L}_{\mathrm{GR}}^{b}$ and $\mathcal{L}_{\mathrm{SAux}}^{b}$ denote the branch-specific Gaussian residual regularization and auxiliary scene supervision losses, respectively, where $b \in \{t, q\}$ indexes the translation and rotation branches. During joint training, the branch-specific losses are averaged over the two branches:

$$
\begin{aligned}
\mathcal{L}_{\mathrm{GR}} &= \frac{1}{2} \left( \mathcal{L}_{\mathrm{GR}}^{t} + \mathcal{L}_{\mathrm{GR}}^{q} \right), \\
\mathcal{L}_{\mathrm{SAux}} &= \frac{1}{2} \left( \mathcal{L}_{\mathrm{SAux}}^{t} + \mathcal{L}_{\mathrm{SAux}}^{q} \right).
\end{aligned}
\tag{1}
$$

During translation-only fine-tuning on Cambridge Landmarks, the CNN backbone and rotation branch are frozen. Accordingly, the two GDGC-specific auxiliary objectives are computed only for the translation branch:

$$
\mathcal{L}_{\mathrm{GR}} = \mathcal{L}_{\mathrm{GR}}^{t}, \qquad \mathcal{L}_{\mathrm{SAux}} = \mathcal{L}_{\mathrm{SAux}}^{t}. \tag{2}
$$

The remaining baseline loss terms follow the original fine-tuning procedure of the corresponding host model. Across both 7 Scenes and Cambridge Landmarks, the weights of the Gaussian residual regularization and auxiliary scene supervision losses in the overall objective are fixed to $\lambda_{\mathrm{GR}} = 10^{-4}$ and $\lambda_{\mathrm{SAux}} = 0.05$, respectively. The spatial-variation coefficient in the Gaussian residual regularization is fixed to $\alpha = 0.1$.

### Data Augmentation

The image preprocessing and data augmentation settings described below are inherited from the original MST (Shavit, Ferens, and Keller 2021), ActMST (Lee, Kim, and Heo

2024), and HyperPose (Ferens and Keller 2025) implementations and are applied unchanged to the corresponding host baselines and GDGC/Hypernet variants in our experiments.

All images are resized such that the shorter side is 256 pixels and normalized using the ImageNet (Deng et al. 2009) channel-wise mean $(0.485, 0.456, 0.406)$ and standard deviation $(0.229, 0.224, 0.225)$. Training on 7 Scenes uses random $224 \times 224$ crops and color jitter $(0.5, 0.5, 0.5, 0.2)$ for brightness, contrast, saturation, and hue. For both Cambridge training stages, images from smaller scenes are sampled more frequently to mitigate the imbalance arising from large differences in scene size. Cambridge joint training uses center $224 \times 224$ crops without color jitter, whereas the subsequent translation fine-tuning stage uses random $224 \times 224$ crops with the same color jitter. During evaluation, all images are center-cropped to $224 \times 224$, and no test-time augmentation is applied.

## ECL Dataset Generation Details

As described in the main paper, ECL extends Cambridge Landmarks with Winter, Summer, and Evening appearance-shift variants. At the time of our experiments, only part of the ECL dataset could be downloaded directly. We therefore generated all three variants using the authors' publicly released code with the fixed random seed specified in the submitted code.

For the Summer variant, we adopted the alternative prompt provided by the authors, `make it looks like a sunny day in the summer`, with a guidance scale of $2.0$, in place of the original prompt, `make it looks like summer with very sunny sky`, which uses a guidance scale of $1.5$. This alternative was used to avoid generating semantically meaningless images.

## Host Backbone and Branch Features

All Transformer-based MS-APR models in our experiments use EfficientNet-B0 (Tan and Le 2019) as the backbone, following the backbone configurations in (Shavit, Ferens, and Keller 2021; Lee, Kim, and Heo 2024; Ferens and Keller 2025).

Following the host-baseline feature-extraction design, the translation and rotation features are taken from different EfficientNet blocks. The translation feature map is extracted from the fourth backbone block and has $112$ channels at a spatial resolution of $14 \times 14$. The rotation feature map is extracted from the third backbone block and has $40$ channels at a spatial resolution of $28 \times 28$. GDGC processes these two-dimensional activation maps before the original projection and tokenization operations of the host models.

# Complexity and Inference Efficiency

GDGC operates on intermediate CNN activation maps rather than the input image. For both host models, the translation and rotation branches process $14 \times 14$ and $28 \times 28$ feature maps, corresponding to $N_t = 196$ and $N_q = 784$ spatial locations, respectively.

Let $N = HW$, $C$ denote the feature dimension, and $L$ the number of Gaussian refinement blocks. The dominant branch-level computational complexity is $\mathcal{O}\big(L(N^2C + NC^2) + N^2C\big)$, with $\mathcal{O}(N^2)$ working memory. The relatively low intermediate resolutions keep the practical overhead moderate. However, the quadratic dependence on $N$ limits scalability to substantially higher-resolution feature maps. Future work will investigate sparse, hierarchical, or approximate affinity construction to reduce the computational and memory costs while preserving input-dependent relational modeling and localization performance.

Table 1 compares the localization performance, parameter count, inference time, and model size of ActMST with the corresponding Hypernet and GDGC variants. Note that the Hypernet variant follows the original HyperPose implementation (Ferens and Keller 2025) and therefore does not retain the full ActMST architecture. Specifically, 2 Transformer encoder layers are removed from each pose branch. Inference time is measured for the complete forward pass on the Cambridge Landmarks test set using $224 \times 224$ inputs, a batch size of 1, and a single NVIDIA GeForce RTX 4090 GPU under the same software environment. Parameter counts and model sizes are measured using the 7 Scenes model configuration.

We further profile ActMST and ActMST+GDGC under three feature map resolutions to evaluate the computational and memory scaling behavior of GDGC (Table 2). The configuration ($14 \times 14 \times 112$ for translation and $28 \times 28 \times 40$ for rotation) corresponds to the original MST-series setting.

# Additional Mechanistic Analysis

## Final-Layer Encoder Activation Visualization

To examine whether the feature enhancement introduced by GDGC remains observable in the output of the subsequent Transformer encoder, we visualize the final-layer encoder activations. For the encoder output $\mathbf{Z} \in \mathbb{R}^{N \times C}$, the activation at spatial token $i$ is defined as

$$a_i = \frac{1}{C} \sum_{c=1}^{C} |Z_{i,c}|,$$

where the absolute value prevents cancellation between positive and negative activations during channel aggregation.

Within each dataset panel, the ActMST and ActMST+GDGC activation maps share the same min–max normalization range, and the difference maps are computed as the normalized ActMST+GDGC activations minus the normalized ActMST activations.

Figure 1 shows localized activation differences in both pose branches, indicating that the feature enhancement introduced before projection and tokenization remains observable in the subsequent Transformer representations. Note that the visualization provides qualitative mechanistic evidence and does not establish a causal relationship between individual activation patterns and localization accuracy.

## Per-Scene Anisotropy Statistics

For each image and branch, we compute the median anisotropy ratio and the percentage of nodes satisfying $ratio_i > 2$, and then average both statistics within each scene. Table 3 reports the resulting scene-level values. Across

| Model | Cambridge Landmarks ($t/r$) | 7 Scenes ($t/r$) | Parameters (M) | Inference time (ms) | Model size (MB) |
|---|---|---|---|---|---|
| ActMST | 1.23/2.40 | 0.18/6.70 | 18.53 | 15.27 | 74.5 |
| + Hypernet | 1.27/2.36 | 0.19/7.42 | 142.67 | 15.58 | 571.1 |
| + GDGC | 1.08/2.22 | 0.17/6.40 | 19.76 | 18.90 | 79.5 |

Table 1: Comparison of localization performance, model capacity, and inference time. The dataset columns report the arithmetic mean of the scene-wise median translation and rotation errors in meters and degrees, respectively.

| Shape (T/R) | Latency (ms) | Peak allocated memory (MiB) | Peak incremental forward memory (MiB) |
|---|---|---|---|
| $7 \times 7 \times 320/14 \times 14 \times 112$ | 13.53→18.69 | 96.06→134.50 | 15.17→15.17 |
| $14 \times 14 \times 112/28 \times 28 \times 40$ | 15.27→18.90 | 130.75→135.73 | 50.13→50.34 |
| $28 \times 28 \times 40/56 \times 56 \times 24$ | 35.76→54.79 | 786.18→787.27 | 705.65→705.77 |

Table 2: Inference latency and GPU memory consumption under different feature-grid resolutions. All measurements use a single RTX 4090 GPU and batch size 1. Values are reported as ActMST → ActMST+GDGC.

| Dataset | Scene | $ratio_t$ | $p_t$ (%) | $ratio_q$ | $p_q$ (%) |
|---|---|---|---|---|---|
| 7 Scenes | Chess | 1.085 | 0.00 | 1.506 | 17.96 |
| | Fire | 1.078 | 0.00 | 1.538 | 16.84 |
| | Heads | 1.083 | 0.00 | 1.587 | 24.25 |
| | Office | 1.079 | 0.00 | 1.485 | 14.40 |
| | Pumpkin | 1.078 | 0.00 | 1.556 | 23.01 |
| | Kitchen | 1.078 | 0.00 | 1.615 | 26.23 |
| | Stairs | 1.087 | 0.00 | 1.760 | 32.57 |
| | Avg. | 1.081 | 0.00 | 1.578 | 22.18 |
| Cambridge | College | 1.289 | 11.14 | 1.501 | 20.62 |
| | Hospital | 1.322 | 10.59 | 1.624 | 28.71 |
| | Shop Facade | 1.281 | 8.96 | 1.602 | 28.87 |
| | St. Mary | 1.275 | 9.45 | 1.599 | 25.26 |
| | Avg. | 1.292 | 10.03 | 1.582 | 25.87 |

Table 3: Scene-level anisotropy statistics on 7 Scenes and Cambridge Landmarks. $ratio_t$ and $ratio_q$ denote the scene-wise averages of the per-image median anisotropy ratios for the translation and rotation branches, respectively. $p_t$ and $p_q$ denote the corresponding scene-wise averages of the percentages of nodes satisfying $ratio_i > 2$.

all scenes, the rotation branch exhibits stronger anisotropy than the translation branch, consistent with the dataset-level macro averages reported in the main paper.

Although the translation branch exhibits weaker anisotropy than the rotation branch, Gaussian distances still contribute to edge weights through source-wise normalization rather than relying solely on absolute anisotropy differences. This is also supported by the isotropic substitution ablation, which increases the average translation error from 0.17 m to 0.19 m (Table 6 in the main paper).

# Additional Experimental Results

## Matched-schedule Comparisons

The matched-schedule comparisons (Table 4) further confirm that GDGC maintains or improves both average localization error metrics over the corresponding baselines under consistent optimization settings.

| Dataset | Method | Original | Matched | + GDGC |
|---|---|---|---|---|
| 7 Scenes | MST | 0.18/7.33 | 0.18/7.33 | **0.17/7.01** |
| | ActMST | 0.18/6.70 | 0.19/6.71 | **0.17/6.40** |
| Cambridge | MST | 1.24/2.73 | 1.19/2.63 | **1.08/2.55** |
| | ActMST | 1.23/2.40 | 1.25/2.46 | **1.08/2.22** |

Table 4: Matched-schedule comparisons on 7 Scenes and Cambridge Landmarks. Each entry reports average median translation/rotation errors (m/°). Original denotes the baseline trained with its original schedule, Matched denotes the baseline retrained using the GDGC training schedule, and + GDGC denotes the corresponding GDGC variant.

## Three-Seed Robustness

The main-paper results in Table 2 report the single-run results obtained following the random-seed setting of the MST series (PyTorch seed 0 and NumPy seed 2). We additionally evaluate MST and MST+GDGC using three PyTorch random seeds (0, 42, and 2026), reporting the mean and sample standard deviation in Table 5.

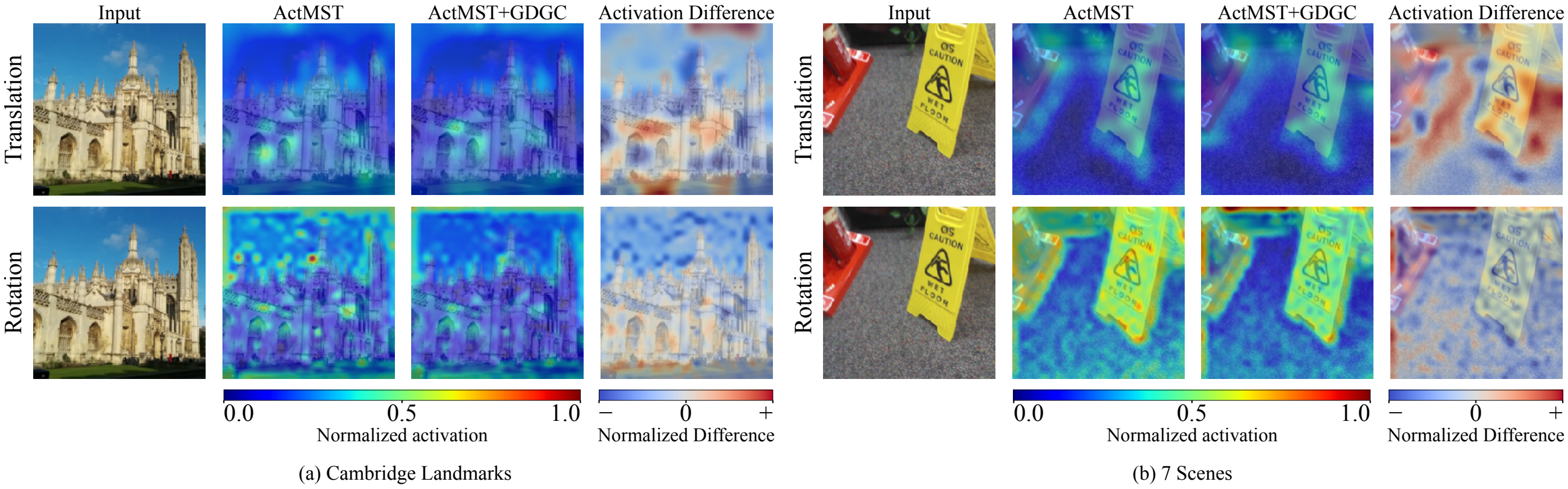


Figure 1: Final-layer Transformer encoder activation maps of ActMST and ActMST+GDGC on representative samples from (a) Cambridge Landmarks and (b) 7 Scenes. Rows show the translation and rotation branches; columns show the input, ActMST, ActMST+GDGC, and the normalized activation difference (GDGC minus ActMST). Maps within each dataset panel share the same min-max normalization range.

| Scene | Translation error (m)↓ | Rotation error (°)↓ | Recall@0.2m/5° (%)↑ | Recall@0.3m/5° (%)↑ |
| --- | --- | --- | --- | --- |
| Chess | 0.101±0.003 / 0.098±0.004 | 4.70±0.07 / 4.92±0.10 | 52.6±1.2 / 49.6±1.5 | 53.9±1.0 / 50.9±1.3 |
| Fire | 0.226±0.018 / 0.222±0.013 | 9.62±0.59 / 9.61±0.62 | 14.0±1.7 / 14.7±1.6 | 15.7±2.3 / 16.1±1.1 |
| Heads | 0.134±0.013 / 0.125±0.004 | 12.1±0.18 / 11.1±0.19 | 12.4±1.1 / 12.5±0.8 | 12.4±1.1 / 12.6±0.7 |
| Office | 0.164±0.004 / 0.167±0.003 | 5.85±0.13 / 5.95±0.14 | 30.7±0.6 / 29.0±1.1 | 37.9±0.8 / 36.4±1.1 |
| Pumpkin | 0.175±0.008 / 0.171±0.012 | 4.70±0.34 / 4.48±0.25 | 39.6±4.4 / 41.8±0.6 | 49.4±5.1 / 51.9±1.2 |
| Red Kitchen | 0.166±0.006 / 0.166±0.002 | 6.16±0.16 / 6.22±0.13 | 23.1±1.3 / 24.9±1.0 | 29.2±0.9 / 29.9±0.3 |
| Stairs | 0.265±0.013 / 0.252±0.011 | 8.72±0.33 / 7.19±0.05 | 3.6±3.1 / 5.7±0.8 | 7.9±4.8 / 11.7±0.9 |
| Average | 0.176±0.002 / 0.172±0.003 | 7.41±0.08 / 7.07±0.08 | 25.1±0.6 / 25.5±0.3 | 29.5±0.6 / 30.0±0.2 |

Table 5: Three-seed robustness results on 7 Scenes. Each entry reports mean±std over three random seeds. Paired values denote MST / MST+GDGC.



\end{document}